%% file: main.tex
\documentclass[letterpaper, 10 pt, conference]{ieeeconf}
\IEEEoverridecommandlockouts
\usepackage{multicol}
\usepackage[bookmarks=true,hidelinks,hyperfootnotes=false]{hyperref}
\usepackage[dvipsnames,table,xcdraw]{xcolor}
\usepackage{amsmath}
\usepackage{units}
\usepackage{caption}
\usepackage{subcaption}
\usepackage{amsfonts}
\usepackage{pdfpages}

\usepackage{eso-pic}
\AddToShipoutPictureBG*{%
  \AtPageUpperLeft{\put(0,-30){\makebox[\paperwidth]{\parbox{0.86\paperwidth}{\centering\footnotesize
  \copyright~2025 IEEE. Personal use of this material is permitted. Permission from IEEE must be obtained for all other uses, in any current or future media, including reprinting/republishing this material for advertising or promotional purposes, creating new collective works, for resale or redistribution to servers or lists, or reuse of any copyrighted component of this work in other works. Accepted version; published in 2025 International Conference on Unmanned Aircraft Systems (ICUAS), pp.~1002--1010, doi:~\href{https://doi.org/10.1109/ICUAS65942.2025.11007822}{10.1109/ICUAS65942.2025.11007822}.}}}}}

\begin{document}

\title{Co-regulated Hierarchical Reinforcement Learning\\for Uncrewed Aircraft System Swarms}

\author{Grant Phillips\textsuperscript{1}, Jemin George\textsuperscript{2}, and Justin Bradley\textsuperscript{3}%
\thanks{This work was funded by the National Science Foundation under grants NSF-2047971, NASA \#80NSSC20M0152, NSRI \#FA4600-20-D-0003, and USDA \#2023-67021-38977, and NSF-2221648.}%
\thanks{\textsuperscript{1}Grant Phillips with the School of Computing at the University of Nebraska-Lincoln, Lincoln, NE}%
\thanks{\textsuperscript{2}Jemin George is with the National Science Foundation, Alexandria, VA}%
\thanks{\textsuperscript{3}Justin Bradley is with the Department of Computer Science at the North Carolina State University, Raleigh, NC}%
}

\maketitle

\begin{abstract}
    Deploying decentralized control strategies for outdoor multi-agent Uncrewed Aircraft Systems (UASs) is challenging due to timing variations, packet loss, and computing resource limitations. In this work we address robustness to these conditions through a novel co-regulated control strategy that varies the periodicity of control inputs and communication with other agents. Co-regulation is applied to a decentralized hierarchical controller consisting of a global component governing inter-group coordination to multiple targets while a local component governs intra-group coordination of the agents as they progress to the target of interest. The control gains are ``gain scheduled'' according to current conditions while a cyber controller schedules the control and communication tasks for execution based on swarm performance. The control gains are found via reinforcement learning and the entire algorithm is deployed on a swarm consisting of 7 custom agents. Our results show the impact of rethinking swarming algorithms with computation and communication resource limitations in mind and indicate we can provide exceptional swarm control utilizing fewer resources while also improving the quality of service for an onboard, anytime collision avoidance algorithm.

\end{abstract}

\input{introduction}
\input{related_work}
\input{controlOfSwarms}
\input{fieldDeployment}
\input{results}

\bibliographystyle{IEEEtran}
\bibliography{references,justin}

\end{document}

%% file: introduction.tex
\section{Introduction}
\label{sec:introduction}

Robotic swarming is an approach taken to fulfill complex mission goals by leveraging the capabilities of multiple robots--enabling faster, resilient, and scalable operations that would be impractical for a single robot to achieve \cite{arnold2019what}.
Similar to single-robot deployments, swarming systems rely on control architectures (or control stacks) to translate high-level mission objectives into low-level vehicle commands \cite{taranta2023warfighting}; however, swarm control stacks must also provide additional swarm-specific tasking -such as communication consensus or collision avoidance- making them more computationally taxing by comparison.
This burden is particularly problematic for swarms composed of size, weight, and power-constrained (SWaP) agents operating in unpredictable environments where safety-critical, real-time decision-making further strains the onboard computational resources.

Computational tasking (e.g. reading sensors, estimation, control input computation) is traditionally structured to follow regular, periodic behavior; that is, the execution intervals for tasks are defined and do not change.
While simple to design and effective in practice, executing all tasking at fixed intervals throughout a robot's mission can waste computational resources as the demand for certain tasks can fluctuate significantly over time.
In the same way a robot's physical actuators respond to changes in system state or environment, the computational (cyber) system must also respond in real time to optimize the performance of the SWaP computing systems used with mobile robots \cite{bradley2015coreg}.
The demand for collision avoidance in tight formations,  communication, and consensus further exacerbate the need for adaptive computational systems in swarming applications.

\begin{figure}
    \centering
    \includegraphics[width=0.95\linewidth]{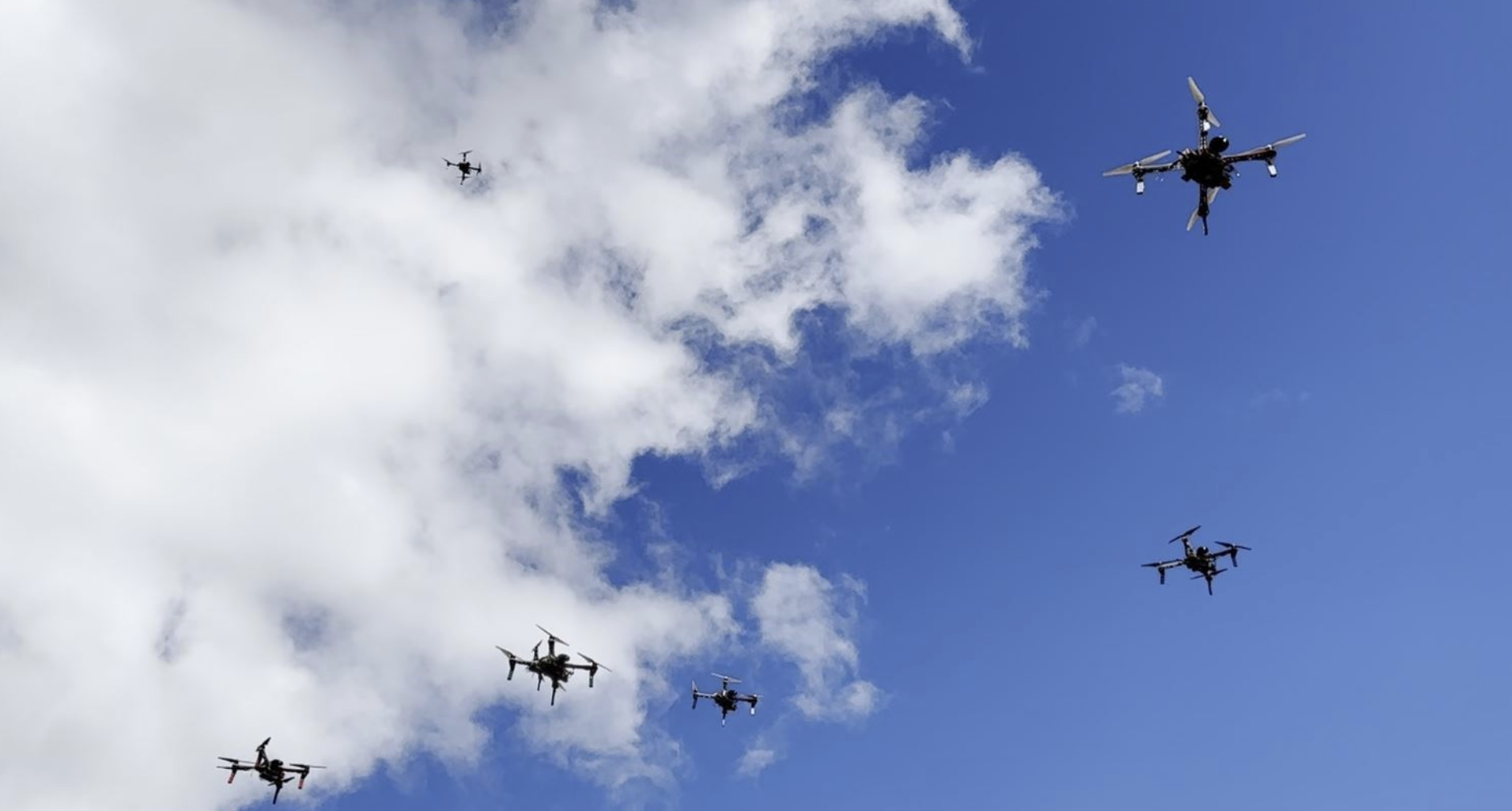}
    \caption{UASs must often fly in tight formations at the risk of colliding, and precise anti-collision methods are computationally costly but not always required. Coupling the cyber system behavior to the physical system state enables realtime adjustment to computational priorities that fit the needs of the vehicle.
    }
    \label{fig:formation}
\end{figure}

Furthermore, decentralized robot control is not trivial, particularly for uncrewed aerial systems (UAS) in outdoor environments (i.e. without high-precision motion capture for localization or WiFi for inter-agent communication).
In contrast to readily available off-the-shelf frameworks for simultaneous localization and mapping (SLAM) like RTAB-Map\footnote{introlab.github.io/rtabmap/} and ORB-SLAM\footnote{github.com/raulmur/ORB\_SLAM}, readily deployable libraries for swarming controllers remain relatively scarce, often requiring new users to create their own solutions.
This is due, in part, to the strong inter-dependence between the swarming goals (e.g. maintain a formation or navigate to this location) and vehicle capability.
Even without motion capture or WiFi, tight swarm formations navigating through cluttered areas  have been demonstrated, but also require specialized, custom sensing payloads \cite{dmytruk2021safe, horyna2022uvdar}.

In this work, we present a new UAS-swarm control stack that includes reinforcement leaning-based control, estimation, and collision detection that does not rely on specialized hardware or WiFi/motion capture.
Additionally, the tasking in the control stack is implemented as a co-regulated system \cite{bradley2015coreg}, enabling each agent to dynamically adjust the controller's update rate based on the need for collision detection time.

%% file: related_work.tex
\section{Related Work}

\textbf{Swarm Control} The benefits of decentralized swarming are realized by each agent following a set of simple rules--implemented as control algorithms and decision processes--that collectively produce the desired group behaviors.
Most often, control stacks transform high-level mission directives into low-level vehicle actuation commands, leading to cooperative behaviors like precise formations (Figure \ref{fig:formation}), optimal area coverage, and trajectory deconfliction without the need for a central controller.
The details of a controller's design are usually tailored to meeting a particular mission's needs; however, most control methods account for--in some capacity--formation and separation, navigation, and obstacle avoidance.

Potential fields have been previously explored as the primary control mechanism for navigating swarm agents towards their goal states; In this approach, agents perceive their environment as a gradient of attractive and repulsive potentials, moving agents towards objectives and away from obstacles using only local environmental sensing (i.e. lidar) \cite{khatib1986real, reynolds1987flocks, dmytruk2021safe}.
While potential fields offer a relatively straightforward approach, they risk agents becoming ``stuck'' in local minima, require tuning the gradient parameters of the attractive/repulsive forces to avoid unstable behaviors, and lack a global awareness of the environment, leading to sub-optimal navigation

Distributed model predictive control (MPC) overcomes several of the shortcomings of potential fields by pursuing mission objectives through optimal trajectory planning, allowing each agent in the swarm to continuously update its path based on local perception and global environmental knowledge \cite{dunbar2006distributed, ferranti2022distributed}.
MPC’s ability to enforce swarm constraints relies on accurate system models; however, for UAS whose dynamics are inherently non-linear, this requirement adds to the already significant computational burden of solving MPC problems in real time.

Simpler, graph-based approaches use a discretized swarm-state-space to leverage established search algorithms like A$^*$ and D$^*$ to plan paths \cite{beni1993swarm,ntakolia2021swarm}.
Graph-based methods and their variants depend on maintaining a shared global representation of the environment and/or agent states, which requires robust inter-agent communication to achieve graph consensus.
Adaptable, multi-agent consensus has been previously investigated \cite{fernando2020coregulated}; unfortunately, reliable inter-swarm communications is a major challenge in swarm field robotics with few affordable satisfactory solutions \cite{arnold2019what, brown2024congestion}.
This raises concerns with respect to the reliability and scalability of graph-based methodologies in the field.

Reinforcement learning (RL) \cite{ernst2024introduction} has provided an effective means of deriving robust optimal control policies for systems that exhibit uncertain behavior or have complex, non-linear models.
However, existing reinforcement learning schemes can only be applied in a centralized manner, which requires pooling swarm-wide state information at a central learner.
This drastically increases communication requirements, resulting in unreasonable learning times and undermines the distributed swarm design.

Hierarchical Reinforcement Learning (HRL) \cite{ma2024hierarchical} has emerged as a powerful technique to provide a fast, data-driven approach to optimally control a swarm of heterogeneous agents to achieve multi-objective goals in uncertain environments \cite{tsubakino2013algebraic}.
An HRL-based approach to decentralized swarm control shows promise at drastically reducing controller design complexity by eliminating the need for accurate system models as well as eliminating the dependence on a central learner that is implicitly required for more traditional RL approaches.

\textbf{Resource Management} A critical challenge for the types of small UAS that provide swarming capabilities in dynamic scenarios is the highly constrained onboard computing and communication resources \cite{arnold2019what}.
Judicious allocation of those resources can become the difference between mission success and failure, particularly if the system becomes overloaded in a contested environment.
Worse yet is that the demands on these resources change directly as a result of the uncertain environment and dynamics of the deployed system, as well as the interaction and relative positioning of the agents in the swarm.
Timing variations, packet loss, and quality of service requirements from supporting onboard algorithms all suggest that robustness can be enhanced via a system that reallocates its resources at runtime to adapt to uncertain conditions.

Rudimentary mission planning has been used to change UAS behavior in situ using finite-state machines; these plans are typically rigid and lack the ability to adapt in realtime.
Variations on this approach using hybrid automata \cite{araujo2014finite} and Markov Decision Processes \cite{hireche2018mdp} offer more flexibility to dynamic mission planning.

Event-triggered control is an efficient approach to regulating a system's behavior with reduced computational overhead \cite{astrom2002sampling}.
In this paradigm, behaviors update only when a system's states deviate past a pre-determined threshold rather than at fixed intervals.
While computationally efficient, care must be taken when using event triggered control tasks as improper thresholds can lead to instability.

Co-regulation control \cite{fernando2020coregulated,zhang2018coregulation}  has emerged as an effective strategy for reallocating computation and communication resources to where they are needed most based on system performance.
In this strategy, the execution periods of control, communication, and other tasks are time-varying, and an onboard computational scheduling algorithm reallocates resources based on an observed system performance measure.
A co-regulated swarm control stack stands to enhance the capability of the swarm agents, and by extension the swarm overall, by dynamically allocating the on-board computational resources to the tasks with the greatest demand.

In this paper, we present a novel swarm-control stack and the performance results gathered from outdoor field experimentation with 7 quadrotors tracking two simultaneous ground targets; the stack includes a decentralized swarm controller and estimator as well as an anytime collision verifier.
Furthermore, to best utilize the limited compute power of our vehicles, the control stack is implemented as a co-regulated system wherein the periodicity of the control tasks vary as the need for verification accuracy changes.
The controller builds on the HRL control scheme proposed in \cite{bai2020}, incorporating modifications to better suit real-world deployments and is explained in detail in Section \ref{sec:coregulation}.
The estimator is based on a trajectory planner and serves to resolve missing state information as a result of lossy inter-agent communication \cite{phillips2023hrl}.
The reachability-based collision verification is implemented as an anytime algorithm as described in \cite{tran2019decentralized} where longer algorithm runtimes yield more accurate results.
Implementation and swarm-deployment details are discussed in Section \ref{sec:fielddeployment}.
We present our results of this strategy from both simulations and deployments in representative outdoor environments in Section \ref{sec:experiments}. This paper makes the following contributions:
\begin{itemize}
    \item A novel, resource-aware hierarchical swarm controller based on reinforcement learning.
    \item A decentralized and co-regulated swarm control stack
    \item Evaluation and demonstration of our decentralized approach on a real UAS swarm testbed in a representative outdoor environment.
\end{itemize}

%% file: controlOfSwarms.tex
\section{Co-regulated Hierarchical Reinforcement Learning Swarm Control}
\label{sec:coregulation}

In this section, we elaborate on our strategy for implementing the HRL approach as a swarm controller and how the limitations of real UAS impact it's design.

\subsection{HRL Setup}
\label{subsec:hrl}

Hierarchical Reinforcement Learning can be used to significantly reduce the time required to learn a control strategy. This is done by breaking a controller into sub-objectives \cite{fattahi2018transformation,ishizaki2015clustered,tsubakino2013algebraic}. Alongside our collaborators we have been developing deployable hierarchical reinforcement learning controllers for use in real-world swarm deployment. Learning-based low-level controllers for UAS can be challenging to implement for several reasons: 1) implementing low-level controllers on existing COTS autopilot stacks requires extensive customization, and 2) resources may be inadequate to execute the learning-based control strategy. Recently we adapted a HRL control strategy shown in simulation to a real-world swarm testbed by redesigning it as an outer-loop controller or planner \cite{phillips2023hrl} and incorporating it into our flight management system. Here we seek to maintain the integrity of the HRL controller in \cite{bai2020} by reducing its resource requirements via co-regulation.

For completeness and context in this work, we summarize our HRL control methodology adapted from \cite{bai2020} and originally presented in \cite{phillips2023hrl}. We consider $p$ UAVs (i.e., agents) with dynamics

\[
m_{i}\ddot{q}_{i}+c_{i}\dot{q}_{i}=u_{i},\qquad i=1,\ldots,p,
\]
where $q_{i}\in\mathbb{R}^{2}$ is the 2D position, $m_{i}$ is the
mass, $c_{i}$ is a damping coefficient, and $u_{i}\in\mathbb{R}^{2}$
is the control input of agent $i$. Letting $x_{i}=\begin{bmatrix}q_{i}^{\top} & \dot{q}_{i}^{\top}\end{bmatrix}^{\top}$
we have
\begin{align*}
\dot{x}_{i} & =G_{i}x_{i}+H_{i}u_{i},\\
G_{i} & =\begin{bmatrix}0_{2} & I_{2}\\
0_{2} & -\frac{c_{i}}{m_{i}}I_{2}
\end{bmatrix}, \quad H_{i}=\begin{bmatrix}0_{2}\\
\frac{1}{m_{i}}I_{2}
\end{bmatrix}.
\end{align*}
In this formulation $m_{i}$, and $c_{i}$ are unknown, motivating
the need for a reinforcement learning approach. The swarm is composed
of $N$ groups, or clusters, tracking $N$ different targets, each
group having $p_{j}$ agents in the group. The state of the $i^{th}$
agent in group $j$ is is $x_{i}^{j},\,i=1,\ldots,p_{j}$. The locations
of the targets, $q_{T}^{j},\,j=1,\ldots,N$ are known and each cluster,
$p_{j}$, is assigned to track a different target.

The control objective is for each group, and hence each agent, to
form a spatially close formation around the assigned target while
keeping the group together to maintain connectivity. To do this, a
reference agent in each group (e.g., agent 1 in group $j$) is selected
and we require
\[
\left|q_{i}^{j}-q_{1}^{j}-q_{i}^{j,d}\right|\longrightarrow0,\,\forall i\in\left\{ 2,\ldots,p_{j}\right\}
\]
for some preselected $q_{i}^{j,d}$. The tracking objective is
\[
\left|\sum_{i=1}^{p_{j}}\frac{1}{N}q_{i}^{j}-q_{T}^{j}\right|\longrightarrow0,\,\forall j.
\]
We seek a Linear Quadratic Integrator formulation.
To start, we rewrite the agent dynamics of a group
\[
\dot{\mathbf{x}}_{j}=A_{j}\mathbf{x}_{j}+B_{j}\mathbf{u}_{j}
\]
where
\begin{align*}
\mathbf{x}_{j} & =\begin{bmatrix}\left(x_{1}^{j}\right)^{\top} & \cdots & \left(x_{p_{j}}^{j}\right)^{\top}\end{bmatrix}^{\top},\\
A_{j} & =\mathrm{diag}\left\{ G_{1}^{j},\ldots G_{p_{j}}^{j}\right\} ,\\
B_{j} & =\mathrm{diag}\left\{ H_{1}^{j},\ldots,H_{p_{j}}^{j}\right\} ,\\
\mathbf{u}_{j} & =\begin{bmatrix}\left(u_{1}^{j}\right)^{\top} & \cdots & \left(u_{p_{j}}^{j}\right)^{\top}\end{bmatrix}^{\top}.
\end{align*}
In the original formulation in \cite{bai2020} integral control is the
non-zero setpoint tracking mechanism. As would be expected, the result
is that deviations of the agents from a direct path to their corresponding
targets were common, but undesirable for generating control outputs. In our testing we found
this issue to produce highly inefficient trajectories with some agents deviating
by up to $\unit[100]{m}$. As a result, here, given the dynamics of
$\mathbf{x}_{j}$, we consider a coordinate transformation, $T$,
and introduce error dynamics to improve performance of the cluster
target tracking, leading to a new state space representation $\mathbf{z}_{j}=T\left(\mathbf{x}_{j}-\mathbf{g}_{j}\right)$ where

\[
\mathbf{z}_{j}=\left(\begin{array}{c}
x_{2}^{j}-x_{1}^{j}\\
x_{3}^{j}-x_{1}^{j}\\
\vdots\\
x_{p_{j}}^{j}-x_{1}^{j}\\
\frac{1}{p_{j}}\sum_{i=1}^{p_{j}}x_{i}^{j}-q_{T}^{j}
\end{array}\right)=\left(\begin{array}{c}
\tilde{z}_{1}^{j}\\
\tilde{z}_{2}^{j}\\
\vdots\\
\tilde{z}_{p_{j}-1}^{j}\\
\bar{z}^{j}
\end{array}\right)-\underbrace{\left(\begin{array}{c}
0\\
0\\
\vdots\\
0\\
q_{T}^{j}
\end{array}\right)}_{\mathbf{g}_{j}}.
\]
Then the dynamics of $\mathbf{z}_{j}$ are given by
\[
\dot{\mathbf{z}}_{j}=TA_{j}T^{-1}\mathbf{z}_{j}+TB_{j}\mathbf{u}_{j}.
\]
$\tilde{z}_{i}^{j}$ includes both relative position and velocity
between each agent and the reference agent. Let $C=\begin{bmatrix}I_{2} & 0_{2}\end{bmatrix}$,
and then for the formation control objective we specify desired setpoints
of $C\tilde{z}_{i}^{j}$ as $q_{i+1}^{j,d},\,i=1,\ldots,p_{j}-1$.
Similarly, for cluster centroid tracking we specify the setpoint of
$C\bar{z}^{j}$ as $q_{T}^{j}$, represented as $\mathbf{g}_{j}$.

Because the setpoints are non-zero, and in addition to the error dynamics,
to improve performance we incorporate integral control. Let $\bar{q}^{j}=\left[\left(q_{2}^{j,d}\right)^{\top},\ldots,\left(q_{p_{j}}^{j,d}\right)^{\top},\left(q_{T}^{j}\right)^{\top}\right]^{\top}$
and define integral control as
\[
\dot{\zeta}_{j}=\left(I_{p_{j}}\otimes C\right)\mathbf{z}_{j}-\bar{q}^{j}.
\]
Let $X_{j}=\begin{bmatrix}\mathbf{z}_{j}^{\top} & \zeta_{j}^{\top}\end{bmatrix}^{\top}$.
The formation control and target tracking objectives can be achieved
by finding the gain minimizing
\begin{align*}
J_{j} & =\int_{0}^{\infty}X_{j}^{\top}\bar{Q}_{j}X_{j}+\mathbf{u}_{j}^{\top}R_{j}\mathbf{u}_{j}dt\\
s.t.\,\dot{X}_{j} & =\underbrace{\begin{bmatrix}TA_{j}T^{-1} & \mathbf{0}\\
\left(I_{p_{j}}\otimes C\right) & \mathbf{0}
\end{bmatrix}}_{\mathbf{\mathcal{A}}_{j}}X_{j}+\underbrace{\begin{bmatrix}TB_{j}\\
\mathbf{0}
\end{bmatrix}}_{\mathbf{\mathcal{B}}_{j}}\mathbf{u}_{j}-\underbrace{\begin{bmatrix}\mathbf{0}\\
\bar{q}^{j}
\end{bmatrix}}_{\alpha_{j}}
\end{align*}
where
\[
\bar{Q}_{j}=\left(\begin{array}{cc}
\bar{Q}_{z,j} & \bar{Q}_{z\zeta,j}\\
\bar{Q}_{\zeta z,j} & \bar{Q}_{\zeta,j}
\end{array}\right)\ge0,\qquad\bar{Q}_{\zeta,j}>0.
\]
The stabilizing gains for this formulation can be found utilizing
the reinforcement learning approach described in Algorithm 1 in \cite{bai2020}.
Our swarm mission is to track two distinct, known targets with two
clusters of agents. All the agents have very similar mass and damping
coefficients, so in the reinforcement learning perturbation process
we select $m_{i}=\unit[1]{kg},$ and $c_{i}=3$ for each agent. We
define a group, or cluster radius of $\unit[3]{m}$ to maintain separation
of the agents within each cluster, but still maintain good communication
connectivity. $\bar{Q}_{j}$ was found via a tuning process balancing
transient performance of the agents moving to their target with minimal
deviations from a straight-line trajectory.

To obtain a combined swarm system model, let
\begin{align*}
\mathcal{G}_{j} & =\left(\begin{array}{c}
\mathbf{g}_{j}\\
\mathbf{0}_{\zeta_{j}}
\end{array}\right),\quad\mathbf{\alpha}=\left(\begin{array}{c}
\alpha_{1}\\
\vdots\\
\alpha_{N}
\end{array}\right)\\
\tilde{\mathbf{x}} & =\underbrace{\left(\begin{array}{c}
X_{1}\\
\vdots\\
X_{N}
\end{array}\right)}_{\mathbf{x}}-\underbrace{\left(\begin{array}{c}
\mathcal{G}_{1}\\
\vdots\\
\mathcal{G}_{N}
\end{array}\right)}_{\mathbf{g}}\\
\tilde{\mathbf{u}} & =-\mathcal{K}\tilde{\mathbf{x}}.
\end{align*}
Then
\[
\dot{\tilde{\mathbf{x}}}=\mathbf{\mathcal{A}}\tilde{\mathbf{x}}+\mathbf{\mathcal{B}}\tilde{\mathbf{u}}-\mathbf{\alpha},
\]
where $\mathbf{\mathcal{A}}$ and $\mathbf{\mathcal{B}}$ are block-diagonal
matrices of $\mathbf{\mathcal{A}}_{j}$'s and $\mathbf{\mathcal{B}}_{j}$'s
respectively. $\mathbf{\alpha}$ is, intuitively, the offset vector
for the integrator states, one set governing error between each agent
in a cluster and the reference agent, and one governing the error
between each agent in a cluster and the centroid of that cluster.
The targets being tracked are constant implying $\dot{\tilde{\mathbf{x}}}=\dot{\mathbf{x}}-\dot{\mathbf{g}}=\dot{\mathbf{x}}$,
and therefore, the closed loop system is
\begin{align}
\Sigma: \dot{\mathbf{x}} & =\mathbf{\mathcal{A}}\left(\mathbf{x}-\mathbf{g}\right)-\mathbf{\mathcal{B}}\mathcal{K}\left(\mathbf{x}-\mathbf{g}\right)-\mathbf{\alpha}.\label{eq:cont-system}
\end{align}

To apply the controller on each agent in a decentralized manner, each agent broadcasts its own state information and collects state information from all other agents forming the full state vector $x_p$. Corresponding control input and state information for a particular agent is extracted from the combined system in Equation \eqref{eq:cont-system}.

\subsection{Co-regulation Setup}

\begin{figure}
    \centering
    \includegraphics[width=0.95\linewidth]{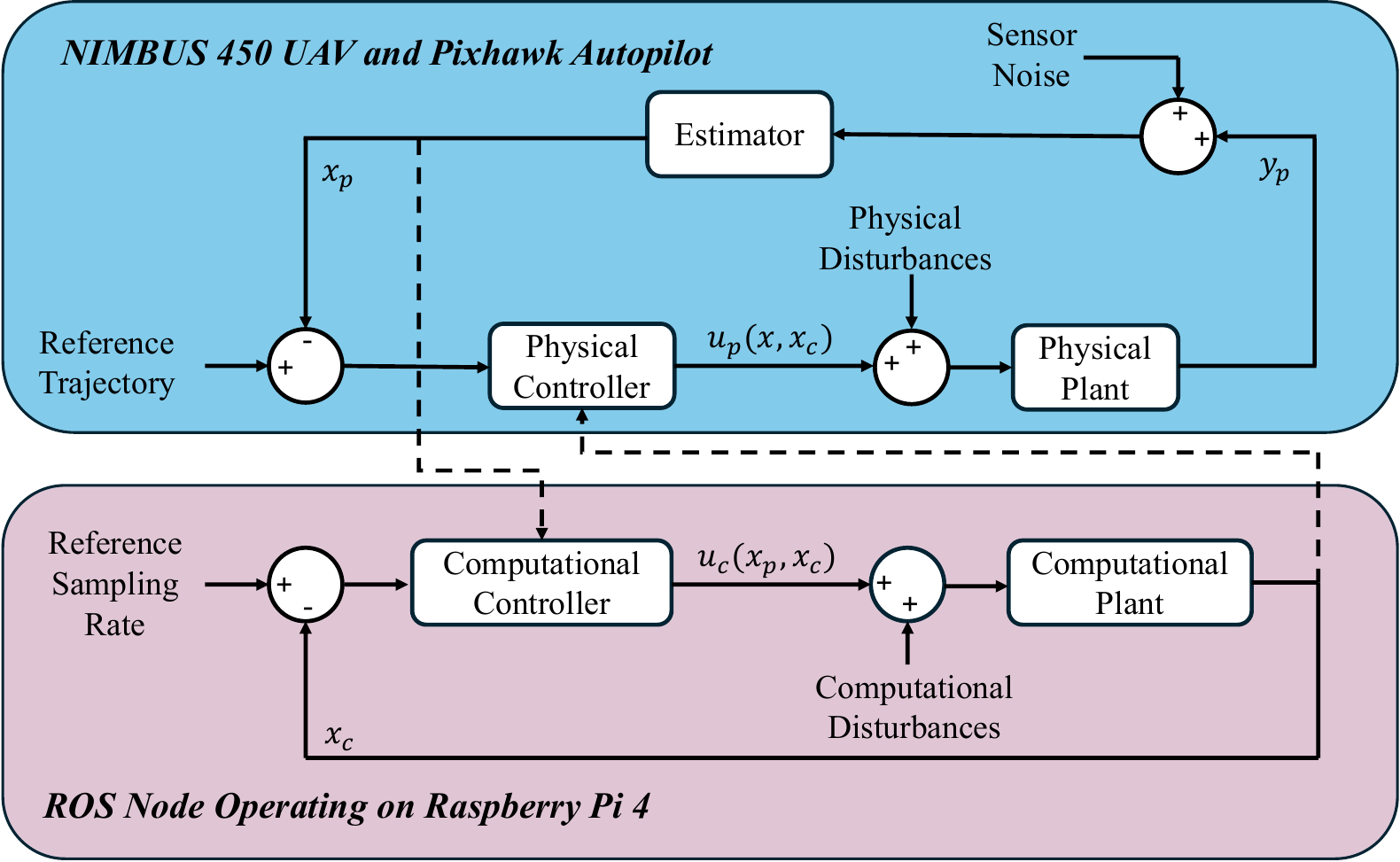}
    \caption{Co-regulated control systems couple a traditional physical plant controller with a computational system model and controller. The physical and cyber systems influence each other's behavior by considering both sets of states in their respective control laws.}
    \label{fig:coreg_loop}
\end{figure}
The co-regulated control architecture used in this work (illustrated in Figure \ref{fig:coreg_loop}) is modeled as an interconnected physical and computational (cyber) system with state space models:
\begin{equation}
\begin{aligned}
\dot{x}_p & =\mathcal{A}\left(x_p-g\right)-\mathcal{B}u_p\left(x_p,x_c\right)-\alpha\\
\dot{x}_c &= u_c\left(x_p,x_c\right)
\end{aligned}
\end{equation}
where $x_p$ is the physical swarm-system state and $x_c$ represents the computational state, while $u_p(x_p,x_c)$ is the control input to the physical system, and $u_c(x_p,x_c)$ is the control input to the cyber system.
The respective physical and cyber control inputs are both functions of $x_p$ and $x_c$, effectively coupling the physical and cyber system.
In this approach, the computational state represents a time-varying sampling rate/control rate used to actuate the physical system and dictates the discrete modality of the controller.
At the same time, the observed physical state is used to adjust the performance of the computational system under the guidance of a cyber control law.
The co-regulated system is a computer-controlled system capable of closed-loop resource allocation by dynamically adjusting the sampling rate, and in conjunction the zero-order holds (ZOH) of the control input. From a control perspective this adds significant complexity via delays and holds over potentially unknown discrete, time-varying intervals. The benefit is the computation cycles, or slack, recovered during times of lower periods that can be put to use elsewhere in the computation system.
In this work states and controls related to the physical system are denoted with a subscript ``$p$'' and states/controls related to the computational (cyber) system are denoted with a ``$c$''.

\subsubsection{Physical System Control}

In this section, we detail the design of the physical system controller. For simplicity, we assume the swarm agents operate in a north-east-down (NED) frame. The HRL control method is used to compute the agent's lateral north and east physical control inputs, $F_n$ and $F_e$, respectively, while a separate PID controller is used to compute the control effort in the down direction, $F_d$.

The HRL control method outlined in Section \ref{subsec:hrl} is continuous in its formulation. Traditionally, a computer-controlled system is discretized around a fixed sampling rate and the control gains stay fixed throughout the life of the controller. But for the proposed co-regulated system the sampling rate varies over time, and as such, we need to find the corresponding discrete HRL controller discretized at all possible rates.
To accommodate this we use an approach similar to gain scheduling \cite{rugh2000research} wherein we ``schedule'' a set of gains discretized at select sampling rates \cite{zhang2018coregulation}.

We consider a finite set of fixed sampling rates $f_i(i = 1,2,3, ..., n)$ as the possible values the cyber state can take on, $f_1$ being the lowest rate and $f_n$ as the highest rate.
A set of discrete gains (gain schedule) is created by using pole-zero matching \cite{franklin2010feedback} to compute the discrete gain at each sampling rate in $f_i$ that corresponds to the continuous, reinforcement-learned gain from Section \ref{subsec:hrl}. These discrete gains are then scheduled according to the currently commanded cyber rate $x_c$.
As the sampling rate changes between the bounds $f_1$ and $f_n$, the corresponding gain, $K_p\left[x_c\left[k\right]\right]$, in the schedule is used to compute the next control input to the physical system at the discrete time index, $k$. We call this gain-scheduled HRL (GSHRL) control.

To complete the discrete model representation, discrete system matrices, $\Phi$ and $\Gamma$, can be computed at each time step, $k$, corresponding to the current cyber state.
The complete discrete physical system can be written as
\begin{multline}
    \label{eq:psys}
    x_p\left[k+1\right] = \\\Phi\left(x_c\left[k\right]\right) \left( x_p\left[k\right] - g \right) + \Gamma\left(x_c\left[k\right]\right)u_p\left[k\right] - \alpha
\end{multline}
while the physical swarm-system input is
\begin{align}
    \label{eq:pcontrol}
    u_p\left[k\right] = -K_p\left[x_c[k]\right] (x_p\left[k\right] - g).
\end{align}
The resulting $u_p\left[k\right]$ from \eqref{eq:pcontrol} is the control input for the \textit{entire} swarm.
In our distributed implementation, each agent, $i$, independently computes $u_{p,i}\left[k\right]$\footnote{Due to communication latency and packet loss, it is likely that $u_p$ will vary from agent to agent.} and then extracts the elements that correspond to its own $F_{n,i}$ and $F_{e,i}$. With $F_{d,i}$ computed from the altitude PID controller, the combined control input for agent $i$ at discrete step $k_i$ is $\mathbf{U}_i[k_i] \in {\mathbb{R}}^3$ where
\begin{align}
   \mathbf{U}_i[k_i] = \left\{ F_{n,i}\left[k_i\right], F_{e,i}\left[k_i\right], F_{d,i}\left[k_i\right] \right\}.
\end{align}
The UAS swarm platform (described in Section \ref{subsec:birds}) is equipped with an embedded inner-loop attitude feedback controller, which accepts commands as roll ($\phi$), pitch ($\theta$), yaw ($\psi$), and thrust ($T$) (RYPT) or $\mathcal{U} \in {\mathbb{R}}^4$. As such, the command inputs $\textbf{U}$ must be transformed from the body-level NED frame to the body-level RYPT frame. Because the command is being mapped ${\mathbb{R}}^3 \to {\mathbb{R}}^4$, we set the yaw, $\psi$, to be constant and 0, and the transform $\mathbf{U} \to \mathcal{U}$ then becomes
\begin{gather*}
    \psi = 0, \\
    \theta = tan^{-1}\left( -\frac{F_n}{F_d} \right),\\
    \psi = tan^{-1}\left( -\frac{F_e}{\sqrt{F^2_n + F^2_d}} \right)\\
    T = \sqrt{F_n^2+F_e^2+F_d^2}.
\end{gather*}
Control commands $\mathcal{U}$ are then sent to and carried out by the vehicle's internal attitude controller.

\subsubsection{Cyber System Control}

The control sampling rate is regulated by a separate controller that seeks to drive the sampling rate towards a desired reference, $x_{c,ref}$, while also considering the performance of the physical system. Similar to previous works on co-regulation \cite{zhang2018coregulation}, the cyber control law $u_c$ is broken down into two terms. The first term scales a quantity we refer to as ``cluster spread'' ($cs$), which is defined for each cluster, $j$, as
\begin{align}
    cs_j = \sqrt{ (x^j_2 - x^j_1)^2 + (x^j_3 - x^j_1)^2 + ... + (x^j_n - x^j_1)^2}.
\end{align}
The cluster spread gives general sense of the distance between ``follower'' agents and the ``lead'' agent. The second component scales the error between the current cyber state and the desired cyber reference state. The cyber control input for an agent $i$ belonging to cluster $j$ then becomes
\begin{align}
\label{eq:ccontrol}
    u_{c,i,j}\left[k\right] = K_{cp} \left( cs_j\left[k\right] \right) - K_c\left(x_c\left[k\right] - x_{c,ref} \right).
\end{align}
The coupling gain $K_{cp}$ is a positive constant that scales the cluster spread and the cyber gain, increasing the sampling rate when cluster spread is high. $K_c$ is a positive constant that scales cyber state error, reducing the sampling rate.
Finally, the discrete cyber system model is given as
\begin{align}
    \label{eq:cyber_sys}
    x_c\left[k+1\right] = x_c\left[k\right] + \frac{1}{x_c\left[k\right]}u_c\left[k\right].
\end{align}
In the event that sampling rate computed from Equation \eqref{eq:cyber_sys} is not represented in the gain schedule, it is rounded up to the nearest value $f_i$.

This cyber control law works to drive the sampling rate towards $x_{c,ref}$ as the cluster spread decreases.
By lowering the sample rate as the agents converge to their formation, slack in the processor schedule increases for auxiliary tasks.
In this work, the slack is used to increase the amount of time that can be used to compute a reachable set in an online verification algorithm we use to detect and avoid collisions between agents.

\subsubsection{Estimation}
\label{subsec:estimation}

We found that robust control authority on the quadrotor platform used for field deployments could be maintained with sampling rates between \unit[10]{Hz} and \unit[30]{Hz}.
Although these rates are manageable for the onboard computational resources (more details in Section \ref{sec:fielddeployment}), these rates are beyond the capabilities of the inter-agent communication networks.
Ideally, each agent would broadcast its current state to the other agents at the maximum sampling rate, however on average, we realize $\sim\unit[1]{Hz}$ of reliable state exchange.
In order to run the controller at the desired rates, an estimator is used to provided timely state updates when inter-agent communication fails to provided actual states.

A new state estimate for $x_p\left[k+1\right]$ is generated immediately after both $u_p\left[k\right]$ and $u_c\left[k\right]$ have been computed according to Equations \eqref{eq:pcontrol} and \eqref{eq:ccontrol}, respectively.
This is done by propagating the physical system forward using $u_p\left[k\right]$ and the discrete physical system model in Equation \eqref{eq:psys}.
Similar to the GSHRL approach, the $\Phi$ and $\Gamma$ matrices are also ``scheduled'' according to the current cyber state.
The control loop then sleeps for the period $\nicefrac{1}{x_c\left[k\right]}$, at which point the values in the estimate of $x_p\left[k\right]$ are updated with the actual states received from other agents, should they arrive.
This approach to swarm state estimation mitigates the effects of limited swarm communication.

%% file: fieldDeployment.tex
\section{Swarm and Deployment Details}
\label{sec:fielddeployment}

\subsection{UAS Details}
\label{subsec:birds}

\begin{figure}
    \centering
    \includegraphics[width=0.95\linewidth]{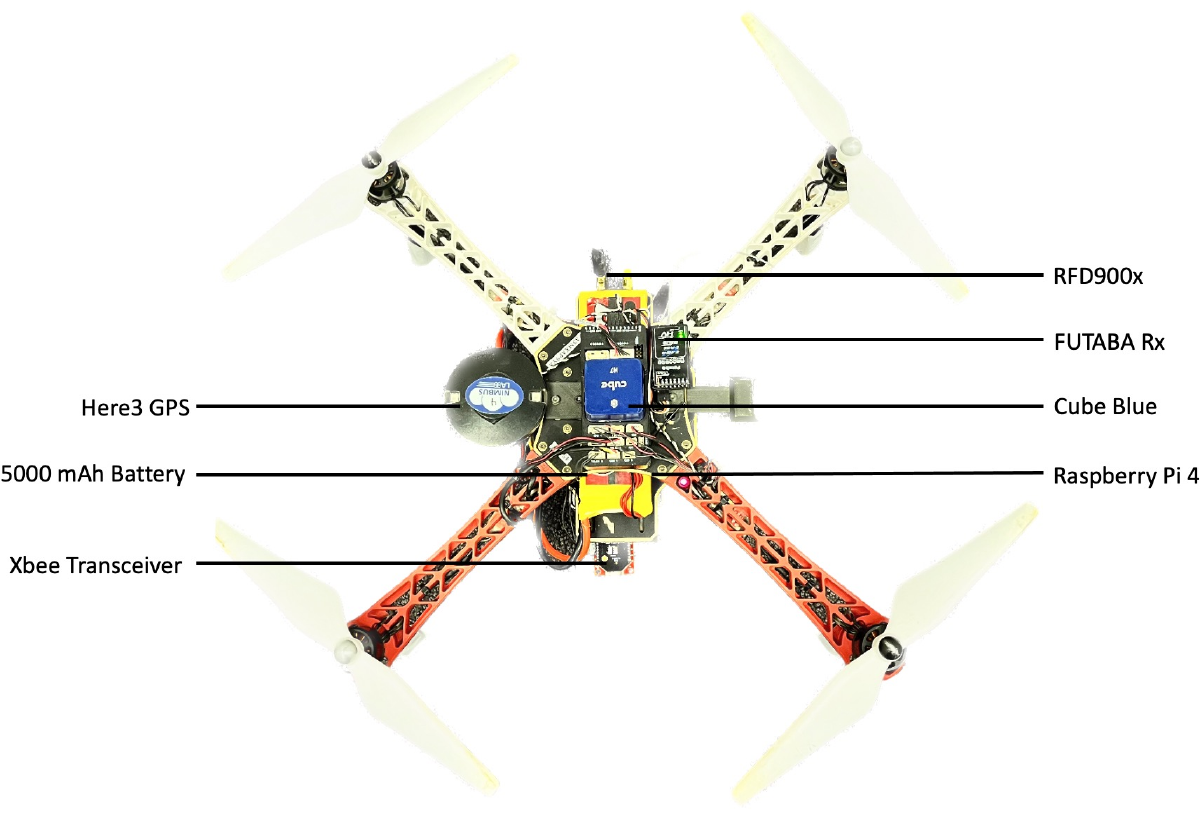}
    \caption{Overview of a single UAS agent used for outdoor experiments.}
    \label{fig:drone}
\end{figure}

The swarm is composed of seven quadrotors custom-built for testing experimental swarm algorithms. Each quadrotor (Figure \ref{fig:drone}) is a 450-sized airframe and Cube Blue autopilot flight management unit (FMU), which provides basic flight controls to the vehicle. A Raspberry Pi 4 (RPi) companion computer is mounted on each vehicle with a serial connection to the Cube Blue, allowing vehicle sensor information to be sent to the RPi and attitude commands to be sent to the Cube Blue.

\subsubsection{Communication}Each agent is fitted with an RFD900 \unit[900]{MHz} radio configured in multi-point network that uses a time-slicing protocol. This network is used primarily for inter-agent communication and as a backup connection to the ground control station (GCS).
Unfortunately, the mobile nature of our swarm combined with the high-bandwidth traffic on the RFD network leads to reliability issues (e.g., high packet loss rates) and at times, high latency.
However, the potentially destabilizing effects of the inter-agent communication latency and reliability are mitigated through the estimator described in Section \ref{subsec:estimation}.
Additionally, each agent uses an XBEE \unit[2.4]{GHz} radio configured in an asynchronous mesh. This network is used strictly for sending GCS commands (i.e., takeoff, return to launch, start/stop controller) to the vehicles.

\subsubsection{Software}

The control stack described in Section \ref{eq:ccontrol} is implemented using the Robot Operating System \cite{quigley2009ros} (ROS), a framework that provides several libraries and tools to build applications targeted towards robotic systems.
Additionally, we use Docker containers and associated tools to efficiently deploy the ROS application across agents; This approach ensures that our control stack is uniformly executed and managed across all quadrotors in the fleet.
Containerization also enables us to enhance testing of the ROS application and software by running the exact code that runs on the hardware against a simulated swarm as well.

\subsection{Deployment Details}

The proposed approach to co-regulated HRL was applied to a swarm of UAS to demonstrate its ability to achieve the mission goals.
Our targeted deployment scenario is to navigate two non-overlapping UAS clusters to two different ground targets simultaneously. The HRL control method does not inherently guarantee trajectory deconfliction. And although we have anti-collision algorithms onboard, because we are using them as part of the experiment mid-air collisions are avoided primarily by spacing the agents at least \unit[3]{m} vertically.
The proposed approach is evaluated based on its ability to navigate the agents into local cluster formations while simultaneously navigating the clusters to ground target locations, all while the computational system is altering the control sampling rate.

\subsection{Computational Resource Reallocation}

The primary benefit to implementing a system's control stack using co-regulation is the ability to dynamically allocate system resources based on the system's performance. In this work, resources saved by slowing the sampling rate are reallocated to an anytime face-lifting algorithm. Details regarding the face-lifting algorithm and how it is used in decentralized UAS collision avoidance can be found in \cite{tran2019decentralized}; here we provide a summary of the key points and how it is applied in this work.

\begin{figure}
    \centering
    \includegraphics[width=0.95\linewidth]{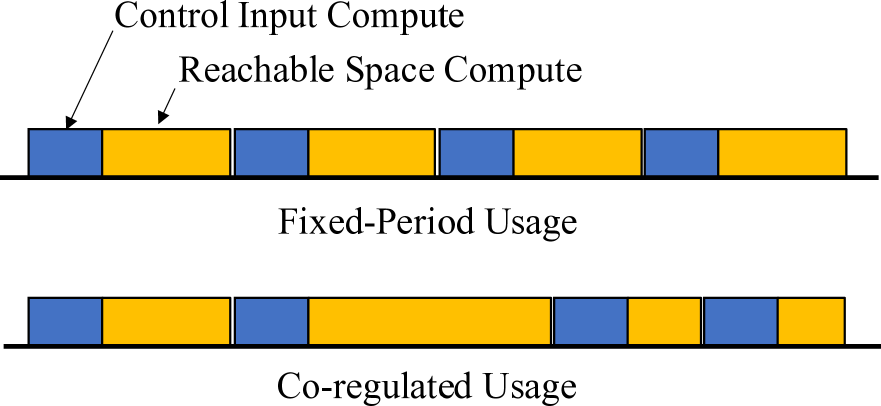}
    \caption{A simplified processor schedule depicting how changing the control sampling rate can increase or decrease the amount of time used for auxiliary tasks. In co-regulation, the sampling rate is adjusted based on the physical system performance and cyber system reference.}
    \label{fig:schedule}
\end{figure}

The face-lifting algorithm \cite{dang1998reachability} takes a dynamic system model and control input and returns an over-approximation of the set of potential states the system could reach some lookahead time, $T$, in the future; these are referred to as reachable sets \cite{tran2020verification}. Reachable sets are often used with formal methods to make safety guarantees in autonomous systems \cite{tran2019decentralized}, which in this context, we use for agent-to-agent collision avoidance. Although the reachable sets are over-approximations, their accuracy can be improved by allowing the face-lifting algorithm to run longer after each control input is computed. The proposed use of the face-lifting algorithm is illustrated in Figure \ref{fig:schedule}, demonstrating that when the sampling rate is reduced, the time available for the face-lifting algorithm is increased. This is particularly helpful considering the cyber system control law in Equation \eqref{eq:ccontrol} works to reduce the sampling rate as agents become close, in turn creating accurate reachable sets when the agents are spatialy close.

%% file: results.tex
\section{Results}
\label{sec:experiments}

\subsection{ROS Simulations}

Our containerized ROS control stack was initially tested in a simulation environment prior to field deployment.
Through simulation, we were able to first validate the application's functionality and performance in a controlled, simulated environment, ensuring that it behaved as expected without risking real hardware.
The simulation tool used in this work is customized from ArduPilot's\footnote{https://ardupilot.org/dev/docs/sitl-simulator-software-in-the-loop.html} software in the loop (SITL) package.
Each agent is simulated by passing artificial inertial measurement unit (IMU) and GPS data from a quadrotor model in an open-air simulation environment into a running version of the ArduCopter flight stack (the same version that is used on the actual UAS).
Each simulated agent is connected to a copy of the co-regulated HRL controller running in the ROS workspace; the ArduCopter and ROS API are bridged via UDP using the MAVLINK \footnote{mavlink.io} protocol.
Additionally, the agents are inter-connected using a central communication hub, or MAVLINK router\footnote{https://github.com/mavlink-router/mavlink-router}, enabling simulated inter-agent communication.
Simulating our control stack against the targeted firmware allows us to gain an understanding of how the real UAS will behave before any actual flights are conducted, and allows us to significantly increase our confidence that bugs in the software have been eliminated.

\begin{figure}
    \centering
    \includegraphics[width=0.95\linewidth]{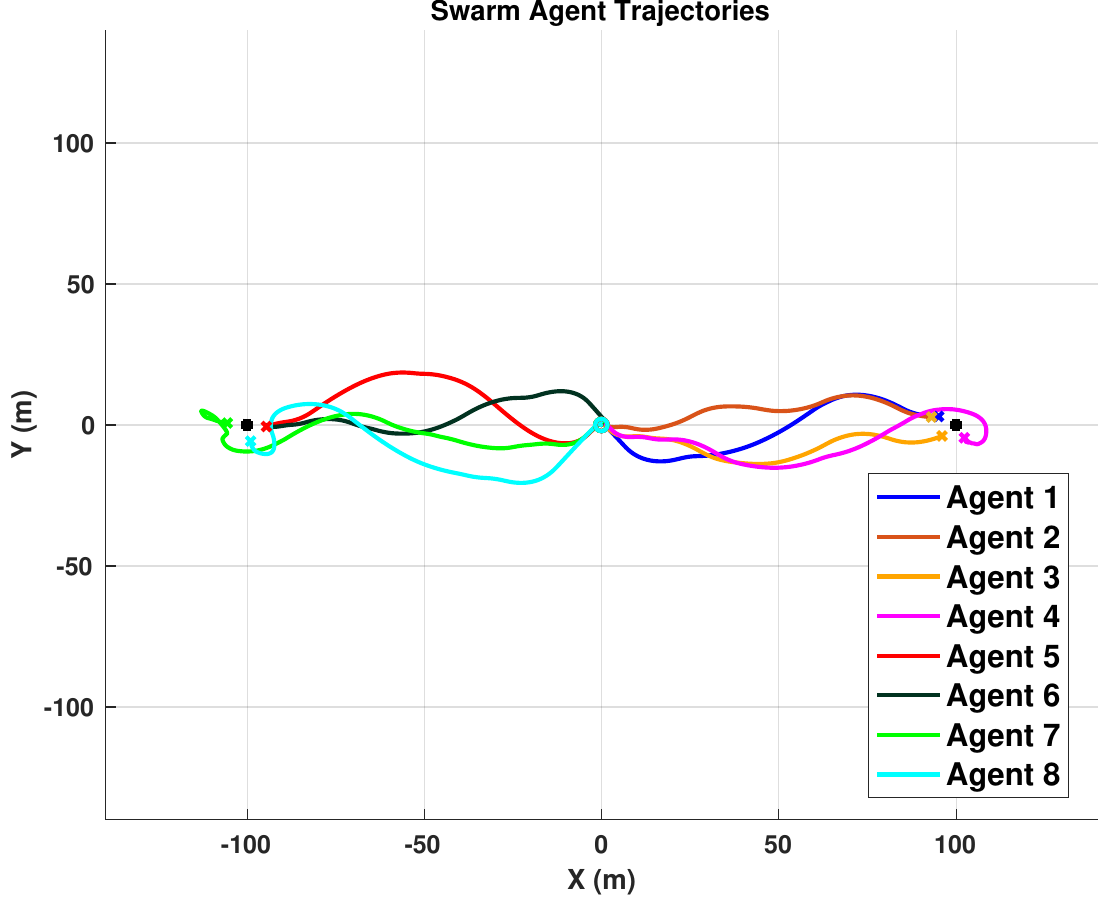}
    \caption{Trajectories from a simulated, co-regulated swarm experiment consisting of 8 agents divided into two clusters of four, with cluster 1 tracking a target at (0,100) and cluster 2 tracking a target at (0,-100). }
    \label{fig:sim_trajectories}
\end{figure}

Figure \ref{fig:sim_trajectories} shows a simulation of the containerized co-regulated HRL controller to give us insight what the two-target tracking mission looks like.
In Figure \ref{fig:sim_trajectories}, the agents are initialized near the origin and the controller moves them towards their respective targets in the desired formation.
Simulations similar to Figure \ref{fig:sim_trajectories} were used to characterize the minimum and maximum controller sampling rates.
It was found (and later validated with real flight experiments) that the minimum sampling rate capable of adequate low-level control is near \unit[10]{Hz} and the differences in system performance become marginal beyond \unit[30]{Hz} making it a suitable upper bound.

\subsection{Outdoor Flight Experiments}

Flight experiments of the swarm of quadrotors described in Section \ref{subsec:birds} were used as a final validation step for the distributed, co-regulated HRL controller. We heavily value outdoor flight experiments on real hardware without motion capture systems and WiFi to represent how swarms are more likely to be deployed in harsh, contested environments. Outdoor experiments spanned two days to conduct eight swarm flights leveraging our FAA-approved COA and appropriate licensing and permissions. Two licensed remote pilots managed backup controllers in case automation failed, and one licensed ground station pilot monitored and commanded the swarm and recorded data. The ground control station is a custom application designed specially for monitoring UAS-swarm missions complete with an map, agent health status, and emergency recall commands.

Similar to the simulations, the sampling rate of the of the co-regulated UAS is regulated by the computational control system in Equations \eqref{eq:ccontrol} and \eqref{eq:cyber_sys}, and the lower\footnote{The lower bound is used as the cyber state reference $x_{c,ref}$} and upper bounds for $x_c$ were set to \unit[10]{Hz} and \unit[30]{Hz}, respectively.
\begin{figure}[h]
    \includegraphics[width=0.95\linewidth]{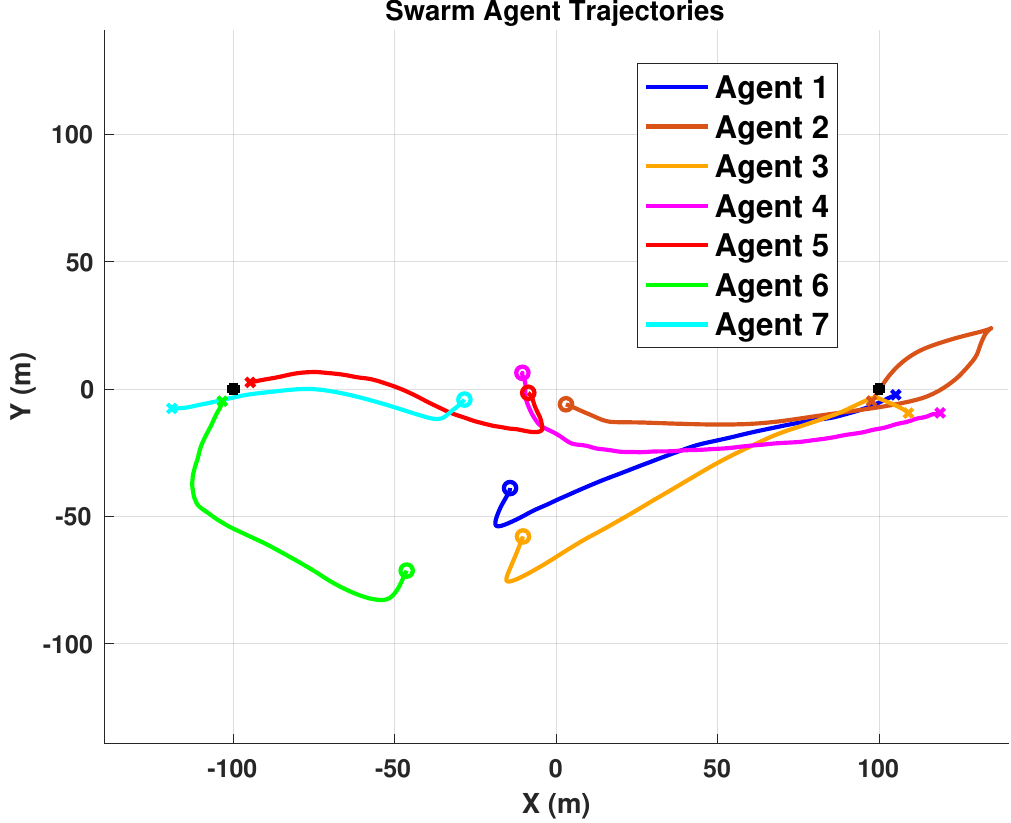}
    \caption{Trajectories from an outdoor swarm experiment on 7 co-regulated quadrotors divided into two clusters, with cluster 1 tracking a target at (0,100) and cluster 2 tracking a target at (0,-100). }
    \label{fig:real_trajectories}
\end{figure}

Flight experiments involved a simultaneous takeoff from the ground to a preset mission altitude, and once at attitude, a GCS command signals the HRL controller to move the agents into formation and move the formations of agents to their ground targets. During a mission, the GCS operator may update a cluster's ground target. Figure \ref{fig:real_trajectories} shows the trajectories recorded during a real flight experiment involving 7 UAS in an adversarial outdoor environment (the 8$^{th}$ UAS was damaged shortly after takeoff and did not complete the experiment). Although the UAS began closer together on the ground, strong winds (\unit[20]{kn} sustained, gusting to \unit[30]{kn}) from the north pushed the UAS south as they ascended to the mission altitudes. Despite the winds, the co-regulated HRL controller was able to navigate the UAS to their target locations. With these results, we were able to conclude that the co-regulated HRL approach is capable of robust UAS swarm control, even in sub-optimal environmental conditions, a trait of which simulation-only validations are bereft.
\begin{figure}[h]
    \includegraphics[width=0.95\linewidth]{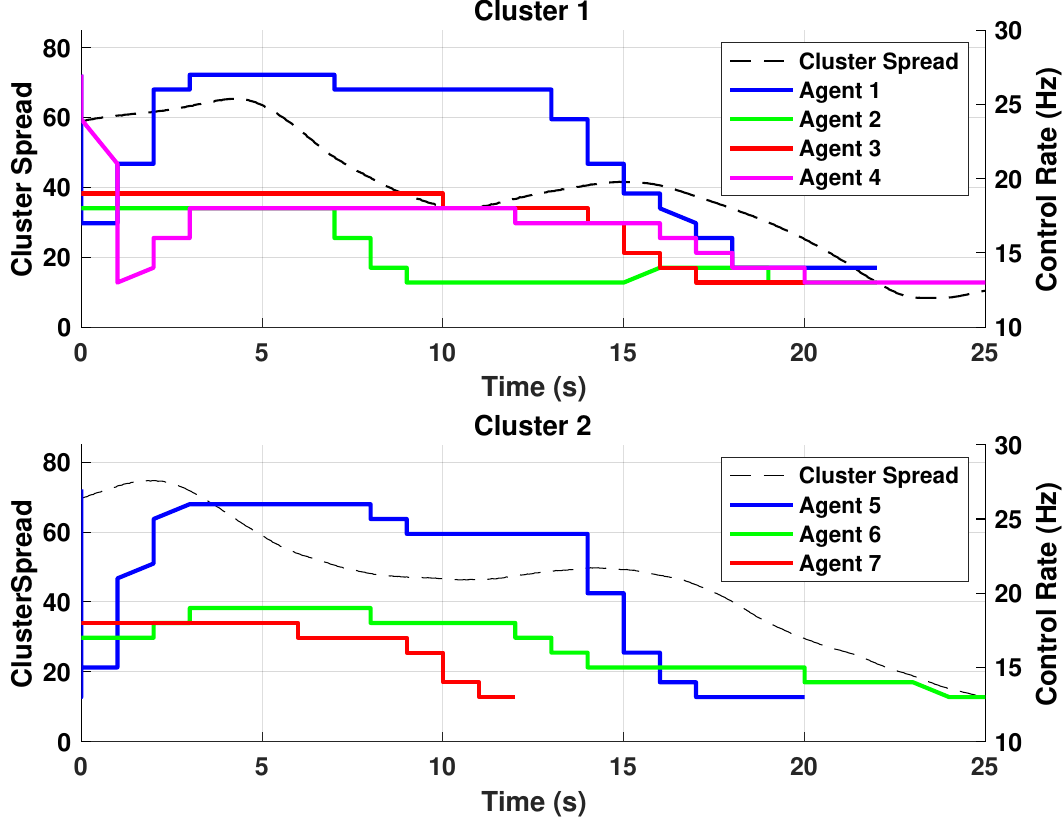}
    \caption{Cyber state trajectories of each cluster's constituent agents compared against the cluster's spread for the duration of the flights.}
    \label{fig:metrics}
\end{figure}

Figure \ref{fig:metrics} shows the cluster spread for each swarm subgroup through the duration of the flight as well as each agent's cyber states. Figure \ref{fig:metrics} indicates that as the agents converge on their formations and ground targets (i.e., the cluster spread decreases), their internal HRL sampling rates decrease to accommodate extended execution of the face-lifting algorithm between control input computations. This is the desired cyber system behavior as the reachable set accuracy becomes more important the closer the agents are to each other.

\begin{figure}[h!]
    \includegraphics[width=0.95\linewidth]{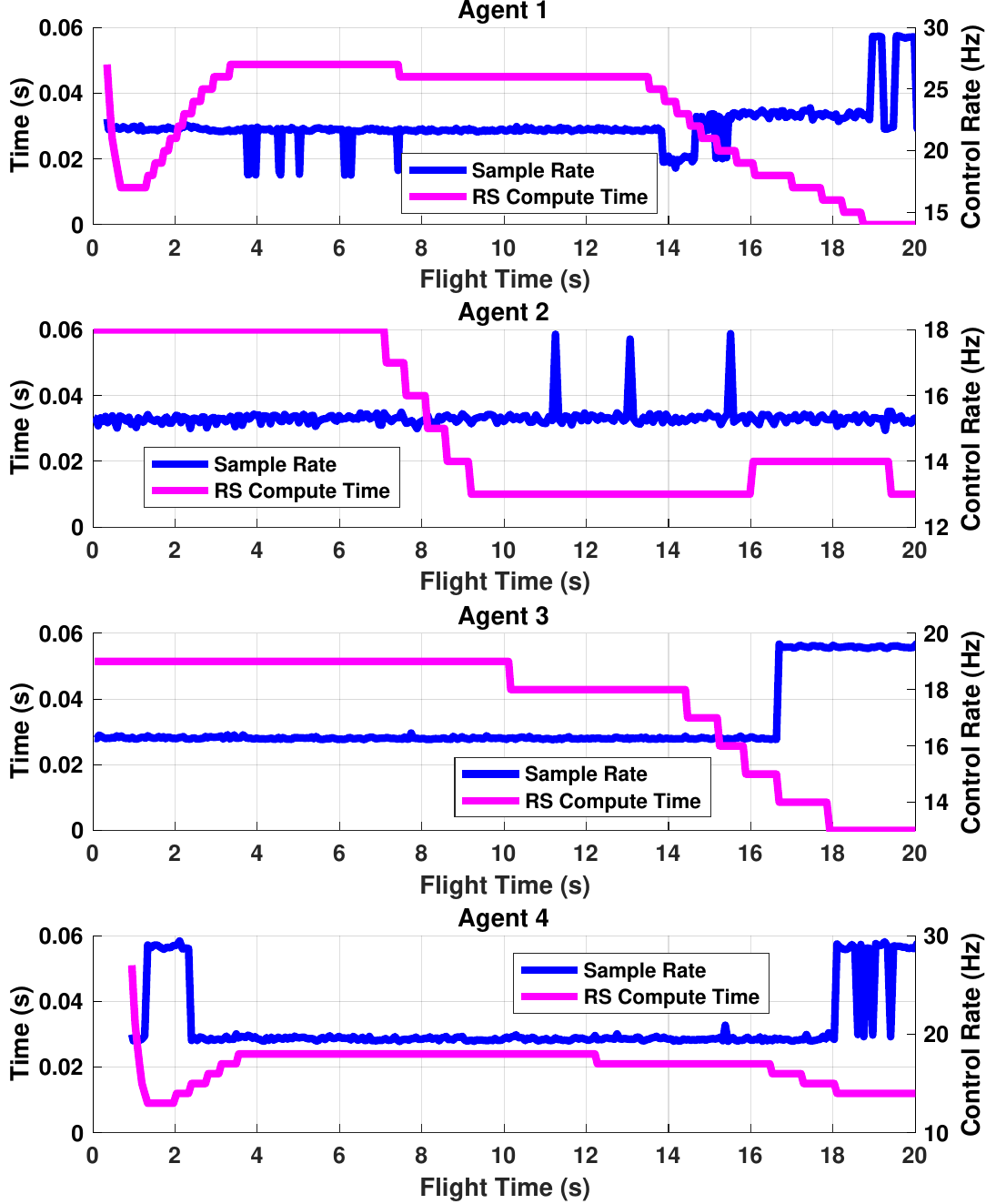}
    \caption{The cyber states from the four-agent cluster are shown plotted against the actual face-lifting algorithm run times.}
    \label{fig:cycle_savings}
\end{figure}

Finally, Figure \ref{fig:cycle_savings} shows the cyber system trajectories and the time used for reachable state computation for the duration of the flight experiments for the agents in cluster 1. In general, the reachable set computation time increases as the sampling rate moves towards the cyber reference. The reachable set computation appears to alternate between approximately \unit[0.03]{s} and \unit[0.06]{s}. This result is somewhat expected as the face-lifting algorithm improves its accuracy by iteratively doubling the computation resolution until it runs out of time. These results gathered from our field deployments further validate the proposed co-regulated approach to multi-agent system control.

\section{Conclusion}

In this work, we have presented a new, resource-aware methodology to swarm control and successfully deployed it on a distributed UAS platform in an outdoor, representative environment.
This milestone in real-world swarming highlights the impacts of cyber-physical system co-design by enhancing the performance and capability of SWAP vehicles.
In future work, we will investigate further expanding the control stack to include other, more computationally taxing tasks and exploring additional approaches to cyber system design.

%% file: main.bbl
\begin{thebibliography}{10}
\providecommand{\url}[1]{#1}
\csname url@samestyle\endcsname
\providecommand{\newblock}{\relax}
\providecommand{\bibinfo}[2]{#2}
\providecommand{\BIBentrySTDinterwordspacing}{\spaceskip=0pt\relax}
\providecommand{\BIBentryALTinterwordstretchfactor}{4}
\providecommand{\BIBentryALTinterwordspacing}{\spaceskip=\fontdimen2\font plus
\BIBentryALTinterwordstretchfactor\fontdimen3\font minus
  \fontdimen4\font\relax}
\providecommand{\BIBforeignlanguage}[2]{{%
\expandafter\ifx\csname l@#1\endcsname\relax
\typeout{** WARNING: IEEEtran.bst: No hyphenation pattern has been}%
\typeout{** loaded for the language `#1'. Using the pattern for}%
\typeout{** the default language instead.}%
\else
\language=\csname l@#1\endcsname
\fi
#2}}
\providecommand{\BIBdecl}{\relax}
\BIBdecl

\bibitem{arnold2019what}
R.~Arnold, K.~Carey, B.~Abruzzo, and C.~Korpela, ``What is a robot swarm: A
  definition for swarming robotics,'' in \emph{2019 IEEE 10th Annual Ubiquitous
  Computing, Electronics \& Mobile Communication Conference (UEMCON)}, 2019,
  pp. 0074--0081.

\bibitem{taranta2023warfighting}
E.~M. Taranta~II, A.~Seiwert, A.~Goeckner, K.~Nguyen, and E.~Cherry, ``From
  warfighting needs to robot actuation: A complete rapid integration swarming
  solution,'' \emph{arXiv preprint arXiv:2304.07651}, 2023.

\bibitem{bradley2015coreg}
\BIBentryALTinterwordspacing
J.~M. Bradley and E.~M. Atkins, ``Optimization and control of cyber-physical
  vehicle systems,'' \emph{Sensors}, vol.~15, no.~9, pp. 23\,020--23\,049,
  2015. [Online]. Available: \url{https://www.mdpi.com/1424-8220/15/9/23020}
\BIBentrySTDinterwordspacing

\bibitem{dmytruk2021safe}
A.~Dmytruk, T.~Nascimento, A.~Ahmad, T.~B{\'a}{\v{c}}a, and M.~Saska, ``Safe
  tightly-constrained uav swarming in gnss-denied environments,'' in \emph{2021
  International Conference on Unmanned Aircraft Systems (ICUAS)}.\hskip 1em
  plus 0.5em minus 0.4em\relax IEEE, 2021, pp. 1391--1399.

\bibitem{horyna2022uvdar}
J.~Horyna, V.~Walter, and M.~Saska, ``Uvdar-com: Uv-based relative localization
  of uavs with integrated optical communication,'' in \emph{2022 International
  Conference on Unmanned Aircraft Systems (ICUAS)}.\hskip 1em plus 0.5em minus
  0.4em\relax IEEE, 2022, pp. 1302--1308.

\bibitem{khatib1986real}
O.~Khatib, ``Real-time obstacle avoidance for manipulators and mobile robots,''
  \emph{The international journal of robotics research}, vol.~5, no.~1, pp.
  90--98, 1986.

\bibitem{reynolds1987flocks}
C.~W. Reynolds, ``Flocks, herds and schools: A distributed behavioral model,''
  in \emph{Proceedings of the 14th annual conference on Computer graphics and
  interactive techniques}, 1987, pp. 25--34.

\bibitem{dunbar2006distributed}
W.~B. Dunbar and R.~M. Murray, ``Distributed receding horizon control for
  multi-vehicle formation stabilization,'' \emph{Automatica}, vol.~42, no.~4,
  pp. 549--558, 2006.

\bibitem{ferranti2022distributed}
L.~Ferranti, L.~Lyons, R.~R. Negenborn, T.~Keviczky, and J.~Alonso-Mora,
  ``Distributed nonlinear trajectory optimization for multi-robot motion
  planning,'' \emph{IEEE Transactions on Control Systems Technology}, vol.~31,
  no.~2, pp. 809--824, 2022.

\bibitem{beni1993swarm}
G.~Beni and J.~Wang, ``Swarm intelligence in cellular robotic systems,'' in
  \emph{Robots and biological systems: towards a new bionics?}\hskip 1em plus
  0.5em minus 0.4em\relax Springer, 1993, pp. 703--712.

\bibitem{ntakolia2021swarm}
C.~Ntakolia and D.~K. Iakovidis, ``A swarm intelligence graph-based pathfinding
  algorithm (sigpa) for multi-objective route planning,'' \emph{Computers \&
  Operations Research}, vol. 133, p. 105358, 2021.

\bibitem{fernando2020coregulated}
\BIBentryALTinterwordspacing
C.~Fernando, C.~Detweiler, and J.~Bradley, ``Co-{{Regulated Information
  Consensus}} with {{Delays}} for {{Multi-Agent UAS}},'' \emph{IEEE Conference
  on Decision and Control}, 2020. [Online]. Available:
  \url{https://doi.org/10.1109/CDC42340.2020.9304068}
\BIBentrySTDinterwordspacing

\bibitem{brown2024congestion}
R.~Brown and J.~A. Adams, ``Congestion analysis for the darpa offset ccast
  swarm,'' \emph{IEEE Transactions on Field Robotics}, 2024.

\bibitem{ernst2024introduction}
D.~Ernst and A.~Louette, ``Introduction to reinforcement learning,'' 2024.

\bibitem{ma2024hierarchical}
X.~Ma, Y.~Yuan, and L.~Guo, ``Hierarchical reinforcement learning for uav-pe
  game with alternative delay update method,'' \emph{IEEE Transactions on
  Neural Networks and Learning Systems}, 2024.

\bibitem{tsubakino2013algebraic}
D.~Tsubakino, T.~Yoshioka, and S.~Hara, ``An algebraic approach to hierarchical
  {{LQR}} synthesis for large-scale dynamical systems,'' in \emph{2013 9th
  {{Asian Control Conference}} ({{ASCC}})}.\hskip 1em plus 0.5em minus
  0.4em\relax {IEEE}, 2013, pp. 1--6.

\bibitem{araujo2014finite}
V.~de~Araujo, A.~P. G.~S. Almeida, C.~T. Miranda, and F.~de~Barros~Vidal, ``A
  parallel hierarchical finite state machine approach to uav control for search
  and rescue tasks,'' in \emph{2014 11th International Conference on
  Informatics in Control, Automation and Robotics (ICINCO)}, vol.~01, 2014, pp.
  410--415.

\bibitem{hireche2018mdp}
C.~Hireche, C.~Dezan, J.-P. Diguet, and L.~Mejias, ``Bfm: a scalable and
  resource-aware method for adaptive mission planning of uavs,'' in \emph{2018
  IEEE International Conference on Robotics and Automation (ICRA)}, 2018, pp.
  6702--6707.

\bibitem{astrom2002sampling}
K.~Astrom and B.~Bernhardsson, ``Comparison of riemann and lebesgue sampling
  for first order stochastic systems,'' in \emph{Proceedings of the 41st IEEE
  Conference on Decision and Control, 2002.}, vol.~2, 2002, pp. 2011--2016
  vol.2.

\bibitem{zhang2018coregulation}
X.~Zhang, S.~Doebbeling, and J.~Bradley, ``Co-regulation of {{Computational}}
  and {{Physical Effectors}} in a {{Quadrotor Unmanned Aircraft System}},'' in
  \emph{Proceedings of the 9th {{ACM}}/{{IEEE International Conference}} on
  {{Cyber-Physical Systems}}}.\hskip 1em plus 0.5em minus 0.4em\relax
  {Proceedings of the 9th ACM/IEEE International Conference on Cyber-Physical
  Systems}, 2018, pp. 119--129.

\bibitem{bai2020}
H.~Bai, J.~George, and A.~Chakrabortty, ``Hierarchical control of multi-agent
  systems using online reinforcement learning,'' in \emph{2020 American Control
  Conference (ACC)}, 2020, pp. 340--345.

\bibitem{phillips2023hrl}
G.~Phillips, J.~M. Bradley, and C.~Fernando, \emph{A Deployable, Decentralized
  Hierarchical Reinforcement Learning Strategy for Trajectory Planning and
  Control of UAV Swarms}.

\bibitem{tran2019decentralized}
H.-D. Tran, L.~V. Nguyen, P.~Musau, W.~Xiang, and T.~T. Johnson,
  ``Decentralized real-time safety verification for distributed cyber-physical
  systems,'' J.~A. P\'erez and N.~Yoshida, Eds., Springer.\hskip 1em plus 0.5em
  minus 0.4em\relax Springer International Publishing, 2019, pp. 261--277.

\bibitem{fattahi2018transformation}
S.~Fattahi, G.~Fazelnia, J.~Lavaei, and M.~Arcak, ``Transformation of optimal
  centralized controllers into near-globally optimal static distributed
  controllers,'' \emph{IEEE Transactions on Automatic Control}, vol.~64, no.~1,
  pp. 66--80, 2018.

\bibitem{ishizaki2015clustered}
T.~Ishizaki, K.~Kashima, A.~Girard, J.-i. Imura, L.~Chen, and K.~Aihara,
  ``Clustered model reduction of positive directed networks,''
  \emph{Automatica}, vol.~59, pp. 238--247, 2015.

\bibitem{rugh2000research}
W.~J. Rugh and J.~S. Shamma, ``Research on gain scheduling,''
  \emph{Automatica}, vol.~36, no.~10, pp. 1401--1425, 2000.

\bibitem{franklin2010feedback}
G.~F. Franklin, J.~D. Powell, and A.~Emami-Naeini, \emph{Feedback Control of
  Dynamics Systems}.\hskip 1em plus 0.5em minus 0.4em\relax Pearson Higher
  Education, 2010.

\bibitem{quigley2009ros}
M.~Quigley, K.~Conley, B.~Gerkey, J.~Faust, T.~Foote, J.~Leibs, R.~Wheeler,
  A.~Y. Ng \emph{et~al.}, ``Ros: an open-source robot operating system,'' in
  \emph{ICRA workshop on open source software}, vol.~3, no. 3.2.\hskip 1em plus
  0.5em minus 0.4em\relax Kobe, Japan, 2009, p.~5.

\bibitem{dang1998reachability}
T.~Dang and O.~Maler, ``Reachability analysis via face lifting,'' in
  \emph{International Workshop on Hybrid Systems: Computation and
  Control}.\hskip 1em plus 0.5em minus 0.4em\relax Springer, 1998, pp. 96--109.

\bibitem{tran2020verification}
H.-D. Tran, W.~Xiang, and T.~T. Johnson, ``Verification approaches for
  learning-enabled autonomous cyber--physical systems,'' \emph{IEEE Design \&
  Test}, vol.~39, no.~1, pp. 24--34, 2020.

\end{thebibliography}
